\documentclass[10pt,twocolumn,letterpaper]{article}

\usepackage[pagenumbers]{cvpr}

\usepackage{iftex}
\ifXeTeX\usepackage[T1]{fontenc}\fi

\usepackage{currfile} %< for \currfilebase macro

\usepackage{caption} %< for "\captionof" commands (teaser)
\renewcommand{\paragraph}[1]{\vspace{.5em}\noindent\textbf{#1.}}

\usepackage{xspace}
\usepackage{colortbl}
\usepackage{tikz}
\definecolor{oursblue}{HTML}{E3EEFA}
\definecolor{closedgray}{HTML}{666666}
\newcommand{\closedentry}[1]{\textcolor{closedgray}{#1}}
\newcommand{\ours}{\rowcolor{oursblue}}
\usepackage{makecell,multirow}
\newcommand{\methodname}{CoW\xspace}
\newcommand{\dataname}{CoW-Data\xspace}
\newcommand{\benchname}{CoW-Bench\xspace}
\definecolor{cvprblue}{rgb}{0.21,0.49,0.74}
\usepackage[pagebackref,breaklinks,colorlinks,allcolors=cvprblue]{hyperref}

\def\confName{CVPR}
\def\confYear{2027}

\title{Chain-of-World: Video Editing\\Where the World Follows the Laws of Physics}

\author{%
Zikang Wang\textsuperscript{1,2,*}\quad Zhao Wang\textsuperscript{2,*}\quad
Zhengtao Wu\textsuperscript{2}\quad Zihao Pan\textsuperscript{3}\quad
Zhengrong Yue\textsuperscript{1}\\[2pt]
Xiangyu Zeng\textsuperscript{4}\quad Wei Li\textsuperscript{2}\quad
Bo Zheng\textsuperscript{2}\quad Yali Wang\textsuperscript{5,\(\dagger\)}\quad
Mengting Chen\textsuperscript{2,\(\ddagger\)}\\[5pt]
{\small \textsuperscript{1}SJTU\quad
\textsuperscript{2}Alibaba\quad
\textsuperscript{3}SYSU\quad
\textsuperscript{4}NJU\quad
\textsuperscript{5}MMLab @ SIAT}\\[3pt]
{\small \textsuperscript{*}Equal contribution\qquad
\textsuperscript{\(\dagger\)}Corresponding author\qquad
\textsuperscript{\(\ddagger\)}Project leader}\\[5pt]
{\small
\href{https://github.com/SpXace/Chain-of-World}{Code}
\enspace\textperiodcentered\enspace
\href{https://huggingface.co/SpXace/Chain-of-World}{Model Weights}
\enspace\textperiodcentered\enspace
\href{https://huggingface.co/datasets/SpXace/CoW-Bench}{CoW-Bench}}%
}

\hypersetup{pdfauthor={Zikang Wang, Zhao Wang, Zhengtao Wu, Zihao Pan, Zhengrong Yue, Xiangyu Zeng, Wei Li, Bo Zheng, Yali Wang, Mengting Chen}}

\begin{document}
% Alibaba English wordmark: https://commons.wikimedia.org/wiki/File:Alibaba_en_logo.svg
% Alibaba symbol: https://github.com/simple-icons/simple-icons/blob/develop/icons/alibabadotcom.svg
\AddToShipoutPicture*{\AtPageUpperLeft{%
  \put(\LenToUnit{59pt},\LenToUnit{-72pt}){%
    \raisebox{-.5\height}{\includegraphics[width=22pt]{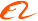}}%
    \hspace{5pt}\raisebox{-.5\height}{\includegraphics[width=57pt]{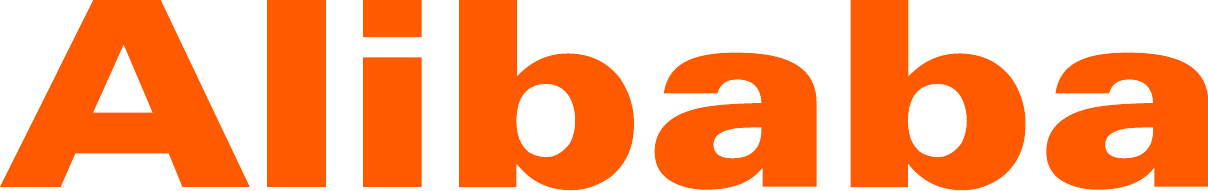}}%
  }%
}}

\twocolumn[{%
\renewcommand\twocolumn[1][]{#1}%
\maketitle
\centering
\includegraphics[width=\linewidth]{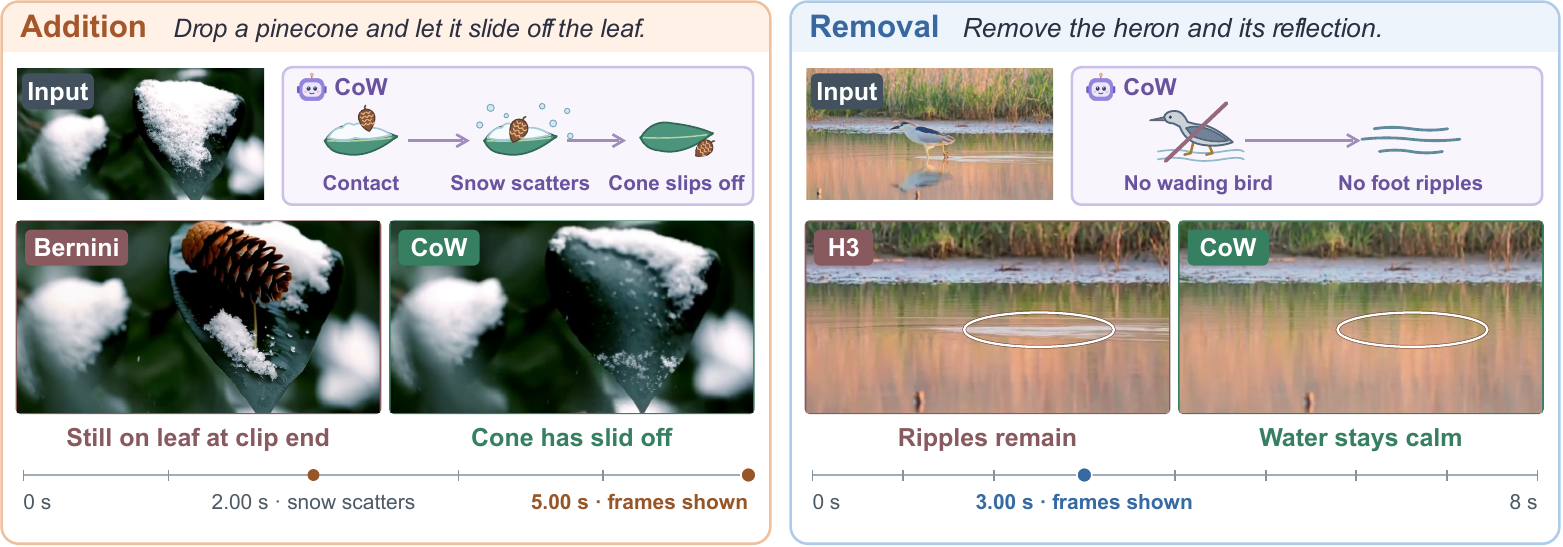}
\captionsetup{hypcap=false}
\captionof{figure}{\textbf{Editing an object changes the scene around it.} The sketches summarize each CoW. Left: both clips show snow scattering at 2.00\,s. At 5.00\,s (Bernini's last frame), the cone still rests on the leaf in Bernini and has slid off in \methodname. Right: the request names the heron and its reflection, leaving ripples implicit. Both editors remove the bird and its reflection. At 3.00\,s, matched crops show ripples along the bird's former path in H3 and calmer water in \methodname. The circles mark the same patch of water. Requests and CoWs are abbreviated.}
\captionsetup{hypcap=true}
\label{fig:teaser}%

\vspace{1em}
}]
\begin{abstract}
Video editing is an important problem in computer vision.
Although great progress has been achieved with diffusion models, existing methods often fail to keep edits consistent with physical laws.
To tackle this problem, we propose a novel Chain-of-World (CoW) agentic framework.
Specifically, CoW refers to a chain-of-thought about how the world changes according to the user input.
It guides an editing model to understand physical movement for world-consistent video editing.
Given a source video and a short user query, a vision-language teacher writes a CoW prompt describing the expected physical changes. These prompts supervise the Reasoner. H3 uses the source video and prompt to generate candidate edits. CoW-Data contains 6.2K video-editing training examples, each consisting of a source video, an editing prompt, and a verified target video.
Second, we train a Reasoner to predict a CoW from the source video and user query, and an Editor to render the physical changes it describes.
We further distill CoW supervision into a standalone Editor that edits directly from the source video and short query.
Finally, we find that existing video editing benchmarks lack the evaluation of physical world changes.
To fill this gap, we construct a new benchmark, CoW-Bench, which consists of 140 real videos covering seven classes of physical consequences.
The full CoW system achieves 77.1\% edit success on CoW-Bench, compared with 41.4\% for its base model (MiniMax H3) and 47.9\% for the best of 13 open-source video editing models.
CoW also improves overall scores over MiniMax H3 on EditVerseBench, OpenVE-Bench, and FiVE.
\end{abstract}
    
\section{Introduction}
\label{sec:intro}

Editing a video changes the world it depicts, and the surrounding scene should respond. A ball dropped into a cup should splash the liquid, and the shadow of a person walking across a sunlit lawn should move with them.
Reasoning about how a scene responds to such interventions is an ability we expect of world models~\cite{cai2026whatifworld,yang2026worldexam}. In real footage, the response must fit the scene, unfold at the right time, and preserve unrelated content.
Diffusion-based editors can add or remove objects on request, yet they often miss the corresponding changes in the scene. A requested object may never appear or may appear without affecting its surroundings. Removing a heron can leave ripples along its former path (\cref{fig:teaser}).
The root cause is that these editors map the user query directly to pixels without thinking about how the world should change.
A user who asks to ``add a ball'' rarely specifies whether it should bounce, cast a shadow, or splash water. The editor must infer these consequences from the scene.
We therefore propose \emph{Chain-of-World} (\methodname), an agentic framework for world-consistent video editing.
A CoW is a chain-of-thought about how the world changes in response to the user query: which object moves, how it moves over time, and how the surrounding scene responds.
This chain guides the editor in rendering the physical response.
\methodname consists of two systems.

\paragraph{CoW generation}
A vision-language teacher (Gemini~3.8 Flash) uses the source video and user query to write a CoW prompt describing the requested edit and its physical consequences. These prompts supervise the Reasoner. H3 then uses the source video and the CoW prompt to generate a candidate edited video. Gemini and human annotators verify the edits before we use them to fine-tune H3 with LoRA.
Each example is anchored in real footage. For removal, the real video is the target. For reversed addition, we remove an object and its effects, then use the edited video as input and the original footage as the target. We also verify the physical consequences of forward additions.
\dataname contains 6.2K video-editing training examples, each pairing a source video and editing prompt with a verified target video.

\paragraph{CoW distillation}
We use the teacher's CoWs and the verified video pairs to train two students. The vision-language \emph{Reasoner} learns to predict a CoW from the source video and short query alone. The video-generation \emph{Editor} learns to render the edit and its physical consequences from that CoW and the source video.
At inference, the Reasoner writes the CoW and the Editor applies the edit without a user-provided mask.
We also distill long-CoW supervision into a standalone Editor. Given the short query, the student matches the velocity predictions of a frozen teacher conditioned on the full CoW, so the standalone Editor can use the source video and short query directly at inference.

\begin{figure*}[t]
\centering
\includegraphics[width=\linewidth]{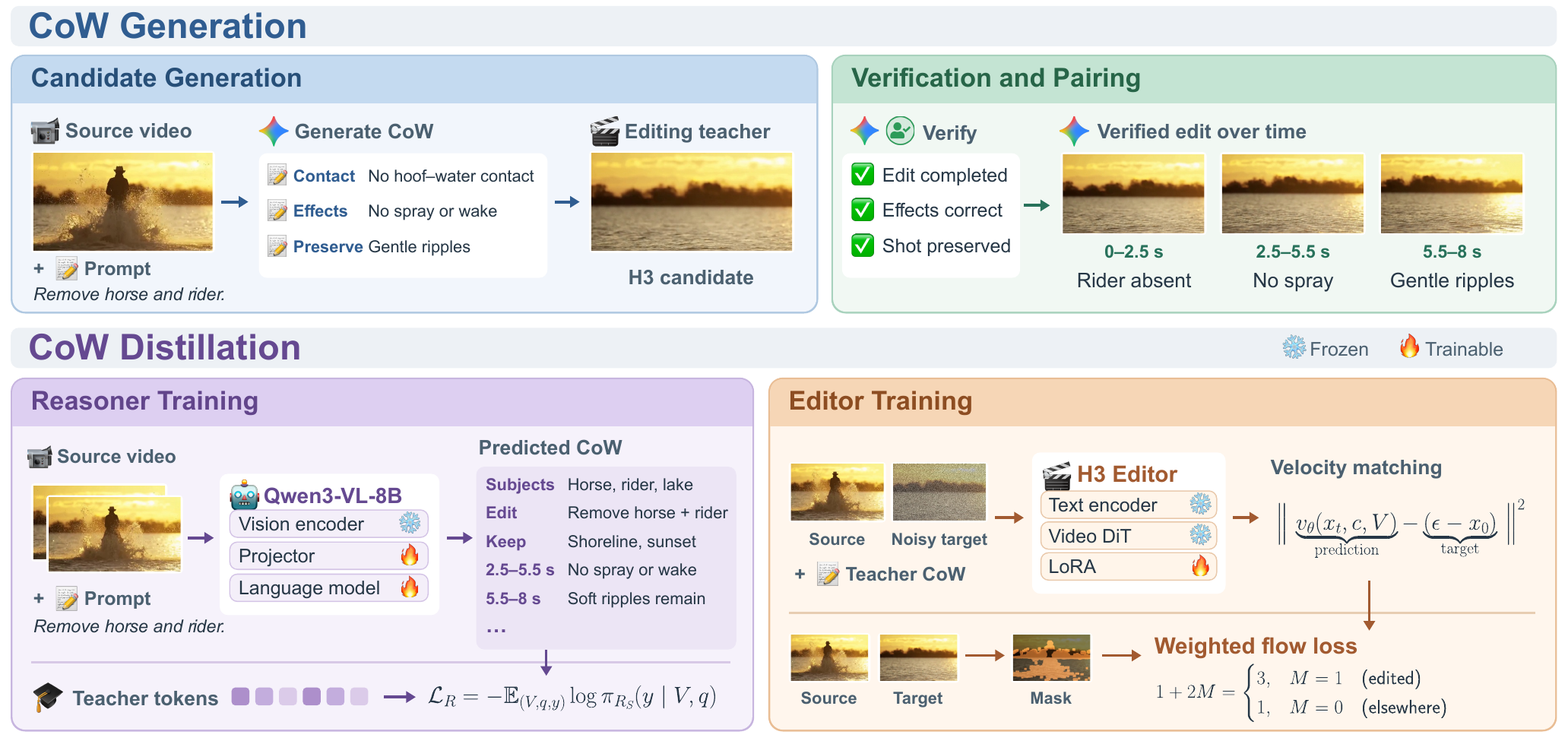}
\caption{\textbf{Chain-of-World generation and distillation.} Given the source video, Gemini expands the user prompt into a CoW for the editing teacher. Gemini and human annotators verify the candidate edit, and the verified video pairs provide targets for LoRA fine-tuning of H3. During distillation, the Reasoner predicts teacher tokens from the video and prompt. The Editor learns from verified pairs conditioned on the teacher CoW, with three times the flow-matching weight in edited regions. The rider-removal prompts are abbreviated. Snowflakes and flames indicate frozen and trainable components, respectively.}
\label{fig:method}
\end{figure*}

\paragraph{CoW-Bench}
Finally, we find that existing video editing benchmarks lack the evaluation of physical world changes.
To fill this gap, we build \benchname, 140 real videos rich in physical interactions, disjoint from existing benchmarks and spanning seven classes of physical consequences with 20 cases each.
Every case comes with a checklist that asks whether the edit itself is completed and whether each consequence obeys physical laws, such as the direction of forces, causal order, and relative proportions, without demanding exact numerical values; a re-composed shot counts as a failure, so that a model cannot score by redrawing the scene.

Under the same short instruction, \methodname succeeds on 77.1\% of the \benchname cases, compared with 41.4\% for its base model MiniMax H3 and 47.9\% for the strongest of 13 open-source video editors, and it wins case-by-case comparisons against both on addition as well as removal.
When every model is given the same reference CoW, the Editor alone reaches 77.9\%, against 60.7\% for the best open-source editor and 64.3\% for H3.
On three public editing benchmarks, EditVerseBench, OpenVE-Bench, and FiVE, \methodname also consistently improves over H3, for example from 6.54 to 7.27 on EditVerseBench and from 68.0\% to 76.1\% on FiVE, showing that the gains do not come at the cost of general editing ability.

Our contributions are as follows:
\begin{itemize}
  \item \textbf{Framework.} We propose Chain-of-World, an agentic framework that makes explicit how the world changes according to the user input, with a CoW generation system of teacher agents and a CoW distillation system of student agents for world-consistent video editing.
  \item \textbf{Data.} \dataname contains 6.2K video-editing training examples built from human-verified edits of real footage.
  \item \textbf{Benchmark.} We build \benchname, covering seven classes of physical consequences, with an evaluation protocol that checks each consequence item by item and penalizes shot re-composition.
  \item \textbf{Results.} \methodname outperforms MiniMax H3 and all 13 open-source editors on addition and removal in \benchname while retaining general editing ability.
\end{itemize}

\section{Related Work}
\label{sec:related}

\paragraph{Video editing models}
Two lines of work are relevant to object editing in videos. General-purpose instruction-guided editors add, replace, or remove objects in response to text. Some use multimodal language models to interpret the instruction in the context of the source video~\cite{jiang2025vace,bai2025ditto,lin2026kiwiedit,liu2026bernini,wei2025univideo}.
These editors focus on the requested change and place fewer constraints on how the surrounding scene responds. For example, a stone may fall into water as instructed while the surface remains still.
A second line of work explicitly models object interactions and their physical effects. In video try-on, iTryOn~\cite{zheng2026itryon} uses 3D hand cues and time-stamped action descriptions to model hand--garment contact and the resulting garment deformation.
In general scenes, Omnimatte~\cite{lu2021omnimatte} groups a subject with effects such as its reflection or wake. Subsequent work uses these associations for layer decomposition~\cite{lee2025genomnimatte} and for removing objects together with their effects~\cite{miao2025rose,wu2026effectlearner}.
For general object editing, work on physical effects has focused primarily on removal, with less attention to addition. Removal can draw on effects already visible in the source video. Addition requires predicting where a new interaction occurs and how its effects unfold.

\paragraph{Data and benchmarks}
General video editing datasets cover a wide range of instructions and operations~\cite{cheng2023insv2v,zi2025senorita,bai2025ditto,he2025openve,ju2025editverse,long2026coinve}, and general editing benchmarks primarily assess instruction following and visual quality~\cite{ju2025editverse,he2025openve,chen2025ivebench}.
Task-specific datasets use different kinds of paired examples for supervision. Tunnel Try-on~\cite{xu2024tunnel} collected 5,350 pairs of person videos and garment images from real e-commerce settings to study garment appearance and consistency across frames as people move.
ROSE~\cite{miao2025rose} renders paired scenes with and without an object to capture the shadows, reflections, and other effects that change when the object is removed.
Overall scores can obscure whether the requested edit and its effects both occur.
ROSE-Bench and BeyondMasks~\cite{miao2025rose,ekin2026beyondmasks} test whether removal eliminates both the object and its effects. Neither evaluates addition.

\section{Method}
\label{sec:method}

\begin{figure*}[t]
\centering
\includegraphics[width=\linewidth]{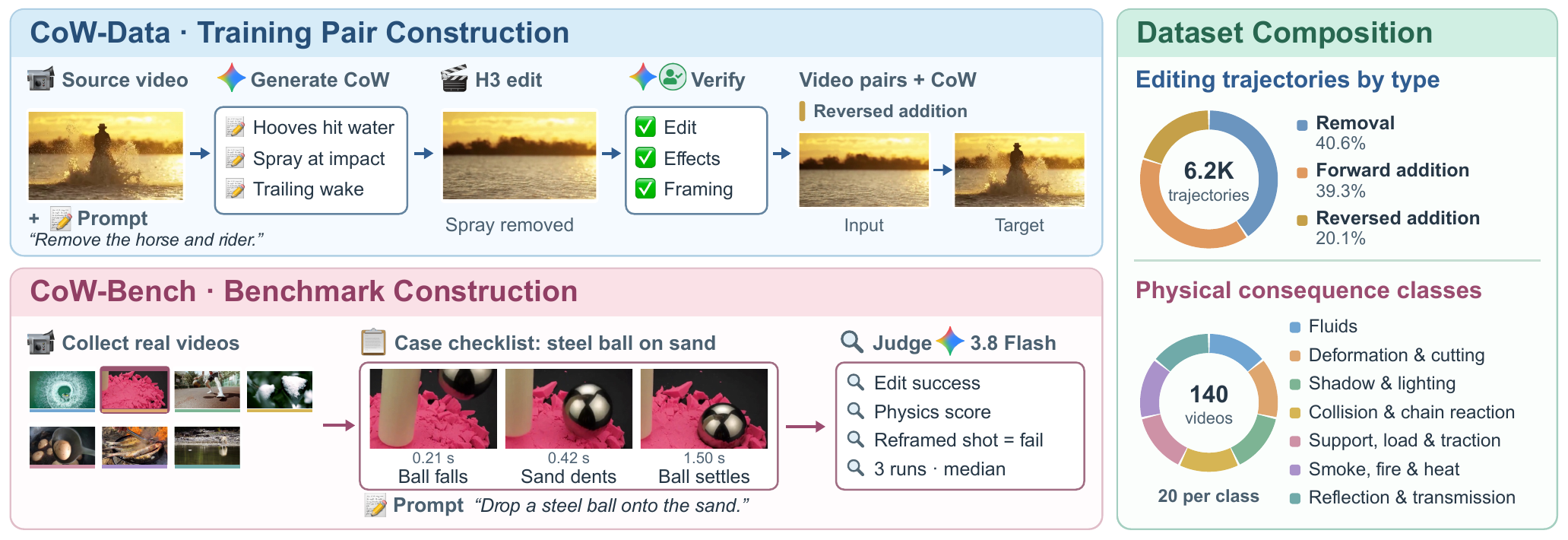}
\caption{\textbf{Construction and composition of \dataname and \benchname.}
Top: Gemini rewrites the user request using the source video, detailing physical interactions and their consequences. Here the editing teacher removes the horse, rider, and hoof spray. Reversing this pair makes the original footage the target for addition. Gemini screens candidates, human annotators review them, and verified edits yield removal, forward-addition, and reversed-addition pairs, each paired with its CoW.
Bottom: Frames from a CoW edit illustrate three checks for the steel-ball case: the ball falls, dents the sand on impact, and comes to rest. Gemini scores each output three times. We report the median and count a change in framing as a failure.
Right: the training pairs are grouped by construction type (removal, forward addition, and reversed addition). Benchmark cases are grouped by physical consequence, with 20 cases in each of seven classes.}
\label{fig:data_bench}
\end{figure*}

\subsection{Overview}
\label{sec:method:overview}

Given an input video $V$ and a short user query $q$, world-consistent video editing asks for an edited video $\hat{V}$ in which the requested edit is carried out, its physical consequences appear or disappear accordingly, and everything else in $V$ is preserved.
\methodname makes the physical response explicit as a chain-of-world $c$, a chain-of-thought about the consequences of $q$. Reasoning and editing are factorized as
\begingroup
\setlength{\abovedisplayskip}{5pt}
\setlength{\belowdisplayskip}{5pt}
\setlength{\abovedisplayshortskip}{3pt}
\setlength{\belowdisplayshortskip}{3pt}
\begin{equation}
  c = R(V, q), \qquad \hat{V} = E(V, c),
  \label{eq:factor}
\end{equation}
\endgroup
where $R$ is a reasoning agent and $E$ is an editing agent.
A CoW has six fields covering the subjects, an edit summary, what to preserve, a timestamped description of the interaction, the scene audio, and background music.
The timestamped field traces each physical consequence from onset to final state.
In the pine cone example in \cref{fig:teaser}, it describes when the cone strikes the leaf, how the impact scatters snow, and when the cone slides off.
In the CoW generation system (\cref{sec:method:gen}), a reasoning teacher first expands the query into a CoW prompt for the editing teacher. The resulting source videos, editing prompts, and verified targets form \dataname.
In the CoW distillation system (\cref{sec:method:distill}), two student agents, a vision-language \emph{Reasoner} and a video-generation \emph{Editor}, are optimized backward on \dataname, so that at inference they implement \cref{eq:factor} with only $(V,q)$ as input (\cref{fig:method}).
We also study a query-only editing branch that absorbs long-CoW supervision into the Editor (\cref{sec:method:query-distill}).
Finally, \benchname (\cref{sec:bench}) evaluates whether an edit triggers the right physical consequences.

\subsection{CoW Generation}
\label{sec:method:gen}
\label{sec:data}

\paragraph{Candidate Generation}
Given a source video and a short user query (\cref{fig:method}, top), the reasoning teacher $R_T$ (Gemini~3.8 Flash) generates a detailed CoW describing which physical interactions should occur or disappear, when they would occur, and how they affect the surrounding scene.
For example, when the user asks to remove the horse and rider in \cref{fig:method}, the CoW specifies that the spray and wake caused by the horse's hooves should disappear while the gentle ripples already present on the water should remain.
The editing teacher $E_T$ (H3) takes the source video and this CoW as input and generates a candidate addition or removal.
These CoWs supervise the Reasoner.

\paragraph{Verification and Pairing}
Gemini screens each candidate at a high frame rate over the full clip, rejecting edits that change the framing, make an object appear abruptly, or produce an implausible physical response.
Human annotators then check that the edit and its consequences follow the query and that the scene outside the edited region stays aligned with the source.
We pair each verified edit with its real source video (\cref{fig:data_bench,tab:data}).
When H3 adds an object to real footage, using the real video as input yields a \emph{forward addition}. Swapping input and target yields a \emph{removal}.
When H3 removes an existing object that causes a visible physical response, swapping input and target yields a \emph{reversed addition}. In this direction, both the object and its consequences in the target come from real footage.
We use the input video, the prompt for the chosen editing direction, and the verified target video to fine-tune H3 with LoRA.
\dataname contains 6.2K video-editing training examples. As shown in \cref{tab:data}, 61\% of the pairs have a real video as their target.
Clips range from 3 to 11.5 seconds (median 8.0 seconds) at 24 frames per second.

\begin{table}[t]
\centering
\small
\begin{tabular}{@{}lccc@{}}
\toprule
Pair type & Input & Target & Share \\
\midrule
Removal & edited & real & 40.6\% \\
Forward addition & real & edited & 39.3\% \\
Reversed addition & edited & real & 20.1\% \\
\bottomrule
\end{tabular}
\caption{Pair types in \dataname. ``Edited'' videos come from human-verified edits of real videos; removal and forward-addition pairs share the same verified edits.}
\label{tab:data}
\end{table}

\subsection{CoW Distillation}
\label{sec:method:distill}

We train two students on \dataname (lower half of \cref{fig:method}). The Reasoner learns to infer the expected physical changes from the source video and query, and the Editor learns to render the changes described by the CoW.

\paragraph{Reasoner Training}
Given a source video $V$ and query $q$, the Qwen3-VL-8B Reasoner $R_S$ predicts the teacher's reasoning output $y$, which ends with the CoW $c$. We train it by minimizing the next-token prediction loss
\begin{equation}
  \mathcal{L}_{R} = -\,\mathbb{E}_{(V,q,y)} \log \pi_{R_S}\big(y \mid V, q\big).
\end{equation}

\paragraph{Editor Training}
We initialize the Editor $E_S$ from H3 and fine-tune it with LoRA on the verified training examples.
For each pair, the Editor learns to generate the target video by flow matching, conditioned on the input video $V$ and its editing prompt $c$.
Let $x_0$ denote the target video latent, $\epsilon$ Gaussian noise, and $x_t=(1-t)x_0+t\epsilon$ the noisy latent at time $t$.
We train the velocity prediction $\hat{v}=v_\theta(x_t,c,V)$ against $\epsilon-x_0$ with the weighted loss
\begin{equation}
  \mathcal{L}_{E} = \mathbb{E}_{t,\epsilon}\Big[\, w(t)\, \operatorname{mean}\big( (1 + \lambda M) \odot \lVert \hat{v} - (\epsilon - x_0) \rVert^2 \big) \Big],
\end{equation}
where $w(t)$ is the scheduler's training weight.
The edited object and its effects usually occupy a small part of the frame. We therefore derive a mask $M$ from differences between the input and target videos, so it covers both the object and the changes it causes in the surrounding scene.
Setting $\lambda=2$ gives latent cells inside the mask three times the loss weight of those outside.

At inference, the Reasoner predicts a CoW from the source video and query. The Editor renders the edit without a mask or reference frame.

\subsection{CoW-to-Query Distillation}
\label{sec:method:query-distill}

\begin{figure}[t]
\centering
\includegraphics[width=\columnwidth]{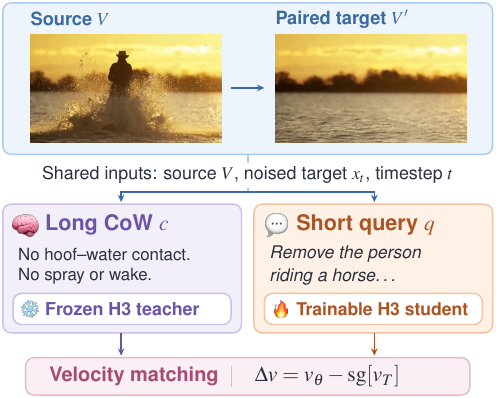}
\caption{\textbf{CoW-to-query distillation.} In the rider-removal example, the frozen teacher sees the physical consequences in the long CoW. The student learns to predict the teacher's velocity from the short request on the same noised target.}
\label{fig:query-distillation}
\end{figure}

We further transfer long-CoW supervision into a standalone editor that accepts the short query directly (\cref{fig:query-distillation}).
Both the frozen teacher and the student start from the same H3 model fine-tuned on short queries.
The teacher receives a long CoW $c$, while the student receives the short query $q$; they share the source video $V$, the noised target latent $x_t$, and the noise level $t$.
Writing their velocity difference as $\Delta v = v_\theta(x_t,q,V)-\operatorname{sg}[v_T(x_t,c,V)]$, we minimize
\begin{equation}
\begin{aligned}
\mathcal{L}_{\mathrm{CQ}} ={}& \mathbb{E}_{t,\epsilon}\!\left[w(t)\operatorname{mean}\!\left(W\odot\lVert\Delta v\rVert^2\right)\right] \\
&+0.05\,\mathcal{L}_{E}(q),
\end{aligned}
\label{eq:query-distillation}
\end{equation}
where $\operatorname{sg}$ stops teacher gradients, $W=1+2M$ uses the edit mask of \cref{sec:method:distill}, and $\mathcal{L}_{E}(q)$ is the same flow-matching objective conditioned on the short query.
The noisy latents come from the paired training targets, and only the student is updated.
At inference, the distilled editor takes $(V,q)$ directly.
\Cref{sec:query-distillation} evaluates this conditional velocity distillation branch separately from the two-agent system.

\subsection{CoW-Bench}
\label{sec:bench}

General editing benchmarks score semantic agreement, temporal smoothness, or visual quality. A barely edited video can score highly on these metrics even when it fails to produce the expected physical response.
\benchname fills this gap (\cref{fig:data_bench}, bottom).

\paragraph{Cases}
\benchname consists of 140 real videos that contain rich physical interactions governed by physical laws, disjoint from existing benchmarks.
They span seven classes of physical consequences with 20 cases each: fluids; deformation and cutting; shadow and lighting; collision and chain reaction; support, load, and traction; smoke, fire, and heat; and reflection and transmission.
ROSE-Bench and BeyondMasks evaluate physical effects only for object removal~\cite{miao2025rose,ekin2026beyondmasks}. To cover addition as well, we include 93 addition cases alongside 47 removal cases.
For the editor comparison in \cref{tab:cow_given}, the reasoning teacher writes a reference CoW from the input video and short user query, using a reference edit when available.

\paragraph{Checklists}
Every case comes with a checklist of atomic checks: whether the edit itself is completed, and whether each consequence obeys physical laws, such as the direction of forces, causal order, and relative proportions, without demanding exact numerical values.
Gemini~3.8 Flash drafts each checklist, and human annotators review it.
For the pine cone in \cref{fig:teaser}, the edit check asks whether the cone falls onto the leaf with a consistent appearance. The physics checks ask whether the snow compresses and scatters on impact, the leaf deflects the falling cone, and the cone gains speed as it slides down and falls off the edge.

\paragraph{Scoring}
Gemini evaluates each output three times. In each run, a change in framing or an edit score of zero sets both scores to zero.
For a partial or complete edit, the \emph{physics score} is the mean score across the physics checks, with a deduction of 0.25 per additional violation (up to 0.50) and a minimum score of zero.
We take the median of the three runs separately for each score. The \emph{edit success rate} is the fraction of cases with a median edit score of 1. We average the per-case physics scores over all cases, so a partially completed edit can receive physics credit.

\section{Experiments}
\label{sec:exp}

\begin{table}[t]
\centering
\footnotesize
\setlength{\tabcolsep}{1.9pt}
\begin{tabular}{@{}clcccc@{}}
\toprule
 & & \multicolumn{2}{c}{Overall} & Add & Remove \\
\cmidrule(lr){3-4}\cmidrule(lr){5-5}\cmidrule(l){6-6}
Type & Method & Succ.$\uparrow$ & Phys.$\uparrow$ & Succ.$\uparrow$ & Succ.$\uparrow$ \\
\midrule
\multirow{2}{*}{\closedentry{\shortstack{Closed-\\source}}} & \closedentry{HappyHorse 1.0 Video Edit} & \closedentry{57.1} & \closedentry{0.702} & \closedentry{45.2} & \closedentry{80.9} \\
 & \closedentry{Kling V3 Omni} & \closedentry{54.3} & \closedentry{0.644} & \closedentry{35.5} & \closedentry{\textbf{91.5}} \\
\midrule
\multirow{13}{*}{\shortstack{Open-\\source}} & Lucy-Edit~\cite{decart2025lucyedit} & 1.4 & 0.053 & 0.0 & 4.3 \\
 & Lucy-Edit 1.1~\cite{decart2025lucyedit} & 2.9 & 0.073 & 3.2 & 2.1 \\
 & Ditto~\cite{bai2025ditto} & 2.1 & 0.082 & 2.2 & 2.1 \\
 & OmniWeaving~\cite{pan2026omniweaving} & 6.4 & 0.158 & 1.1 & 17.0 \\
 & Omni-Video 2~\cite{yang2026omnivideo2} & 6.5 & 0.093 & 4.3 & 10.6 \\
 & Qwen-VE~\cite{bai2026qwenve} & 5.0 & 0.081 & 0.0 & 14.9 \\
 & VideoCoF~\cite{yang2025videocof} & 10.0 & 0.200 & 5.4 & 19.1 \\
 & CoinVE-Edit~\cite{long2026coinve} & 13.6 & 0.250 & 5.4 & 29.8 \\
 & UniVideo~\cite{wei2025univideo} & 13.6 & 0.237 & 2.2 & 36.2 \\
 & Kiwi-Edit~\cite{lin2026kiwiedit} & 14.3 & 0.250 & 4.3 & 34.0 \\
 & JoyAI~\cite{xiao2026joyai} & 22.1 & 0.393 & 5.4 & 55.3 \\
 & SAMA~\cite{zhang2026sama} & 24.3 & 0.351 & 4.3 & 63.8 \\
 & Bernini~\cite{liu2026bernini} & 47.9 & 0.639 & 33.3 & 76.6 \\
\midrule
Base & MiniMax H3 & 41.4 & 0.435 & 40.9 & 42.6 \\
\ours Ours & \textbf{\methodname} & \textbf{77.1} & \textbf{0.810} & \textbf{69.9} & \textbf{91.5} \\
\bottomrule
\end{tabular}
\caption{\textbf{Main comparison on \benchname using the original short queries.} \methodname uses both the Reasoner and the Editor. Succ. denotes edit success (\%) and Phys. the physics score.}
\label{tab:main}
\end{table}

\begin{table*}[t]
\centering
\footnotesize
\setlength{\tabcolsep}{3.0pt}
\begin{tabular}{@{}clcccccccc@{}}
\toprule
Type & Method & Fluids & \makecell{Deformation\\\& cutting} & \makecell{Shadow\\\& lighting} & \makecell{Collision \&\\chain reaction} & \makecell{Support, load\\\& traction} & \makecell{Smoke, fire\\\& heat} & \makecell{Reflection \&\\transmission} & All \\
\midrule
\multirow{2}{*}{\closedentry{\shortstack{Closed-\\source}}} & \closedentry{HappyHorse 1.0 Video Edit} & \closedentry{70} & \closedentry{55} & \closedentry{70} & \closedentry{45} & \closedentry{55} & \closedentry{45} & \closedentry{60} & \closedentry{57.1} \\
 & \closedentry{Kling V3 Omni} & \closedentry{80} & \closedentry{50} & \closedentry{65} & \closedentry{30} & \closedentry{45} & \closedentry{40} & \closedentry{70} & \closedentry{54.3} \\
\midrule
\multirow{13}{*}{\shortstack{Open-\\source}} & Lucy-Edit~\cite{decart2025lucyedit} & 0 & 0 & 0 & 0 & 0 & 0 & 10 & 1.4 \\
 & Lucy-Edit 1.1~\cite{decart2025lucyedit} & 0 & 0 & 5 & 0 & 5 & 5 & 5 & 2.9 \\
 & Ditto~\cite{bai2025ditto} & 0 & 0 & 5 & 5 & 0 & 0 & 5 & 2.1 \\
 & OmniWeaving~\cite{pan2026omniweaving} & 10 & 5 & 15 & 0 & 5 & 5 & 5 & 6.4 \\
 & Omni-Video 2~\cite{yang2026omnivideo2} & 10 & 0 & 0 & 10 & 0 & 10 & 15 & 6.5 \\
 & Qwen-VE~\cite{bai2026qwenve} & 15 & 0 & 5 & 0 & 0 & 5 & 10 & 5.0 \\
 & VideoCoF~\cite{yang2025videocof} & 10 & 0 & 15 & 0 & 10 & 10 & 25 & 10.0 \\
 & CoinVE-Edit~\cite{long2026coinve} & 20 & 5 & 15 & 5 & 10 & 15 & 25 & 13.6 \\
 & UniVideo~\cite{wei2025univideo} & 10 & 5 & 35 & 0 & 0 & 15 & 30 & 13.6 \\
 & Kiwi-Edit~\cite{lin2026kiwiedit} & 15 & 5 & 15 & 5 & 20 & 10 & 30 & 14.3 \\
 & JoyAI~\cite{xiao2026joyai} & 20 & 20 & 40 & 10 & 10 & 15 & 40 & 22.1 \\
 & SAMA~\cite{zhang2026sama} & 35 & 20 & 35 & 15 & 20 & 10 & 35 & 24.3 \\
 & Bernini~\cite{liu2026bernini} & 70 & 30 & 65 & 35 & 45 & 25 & 65 & 47.9 \\
\midrule
Base & MiniMax H3 & 50 & 40 & 50 & 40 & 40 & 20 & 50 & 41.4 \\
\ours Ours & \textbf{\methodname} & \textbf{90} & \textbf{80} & \textbf{90} & \textbf{50} & \textbf{75} & \textbf{60} & \textbf{95} & \textbf{77.1} \\
\bottomrule
\end{tabular}
\caption{\textbf{Edit success (\%) per class of physical consequence on \benchname} under the same short user query. Each class has 20 cases (addition and removal pooled), so one case corresponds to 5 points. \methodname is the best in every class.}
\label{tab:class}
\end{table*}

\begin{table}[t]
\centering
\footnotesize
\setlength{\tabcolsep}{2.5pt}
\begin{tabular}{@{}lcccc@{}}
\toprule
 & Add & Remove & \multicolumn{2}{c}{Overall} \\
\cmidrule(lr){2-2}\cmidrule(lr){3-3}\cmidrule(l){4-5}
Method & Succ.$\uparrow$ & Succ.$\uparrow$ & Succ.$\uparrow$ & Phys.$\uparrow$ \\
\midrule
Ditto~\cite{bai2025ditto} & 3.2 & 0.0 & 2.1 & 0.082 \\
Lucy-Edit 1.1~\cite{decart2025lucyedit} & 2.2 & 6.4 & 3.6 & 0.088 \\
Qwen-VE~\cite{bai2026qwenve} & 0.0 & 19.1 & 6.4 & 0.098 \\
OmniWeaving~\cite{pan2026omniweaving} & 5.4 & 14.9 & 8.6 & 0.174 \\
Omni-Video 2~\cite{yang2026omnivideo2} & 5.4 & 23.4 & 11.5 & 0.156 \\
CoinVE-Edit~\cite{long2026coinve} & 4.3 & 29.8 & 12.9 & 0.271 \\
VideoCoF~\cite{yang2025videocof} & 10.8 & 23.4 & 15.0 & 0.291 \\
UniVideo~\cite{wei2025univideo} & 3.2 & 38.3 & 15.0 & 0.254 \\
Kiwi-Edit~\cite{lin2026kiwiedit} & 2.2 & 46.8 & 17.1 & 0.209 \\
SAMA~\cite{zhang2026sama} & 5.4 & 61.7 & 24.3 & 0.310 \\
JoyAI~\cite{xiao2026joyai} & 9.7 & 61.7 & 27.1 & 0.450 \\
Bernini~\cite{liu2026bernini} & 50.5 & 80.9 & 60.7 & 0.760 \\
\midrule
MiniMax H3 (base) & 64.5 & 63.8 & 64.3 & 0.676 \\
\ours Editor (ours) & \textbf{72.0} & \textbf{89.4} & \textbf{77.9} & \textbf{0.835} \\
\bottomrule
\end{tabular}
\caption{\textbf{Editor comparison with a shared reference CoW.} All editors receive the same CoW for each case. For Editor, the removal cases are taken from a separate run on the same removal cases.}
\label{tab:cow_given}
\end{table}

\begin{table}[t]
\centering
\footnotesize
\setlength{\tabcolsep}{4pt}
\begin{tabular}{@{}llcc@{}}
\toprule
Reasoner (VL) & Editor (generation) & Succ.$\uparrow$ & Phys.$\uparrow$ \\
\midrule
-- & H3 & 41.4 & 0.435 \\
untrained VLM & H3 & 54.3 & 0.610 \\
Reasoner & H3 & 65.0 & 0.680 \\
\midrule
-- & Editor & 47.9 & 0.544 \\
untrained VLM & Editor & 60.7 & 0.688 \\
\ours Reasoner & Editor & \textbf{77.1} & \textbf{0.810} \\
\bottomrule
\end{tabular}
\caption{\textbf{Ablation of the two students on \benchname}, all with the same short user query as external input. The first column writes the CoW for the second; ``--'' passes the raw query directly, and the untrained VLM is Qwen3-VL-8B prompted with a format example. Reasoner + Editor is the full \methodname.}
\label{tab:ablation}
\end{table}

\begin{table*}[t]
\centering
\footnotesize
\setlength{\tabcolsep}{6pt}
\begin{tabular}{@{}lccccccccc@{}}
\toprule
 & \multicolumn{3}{c}{EditVerseBench (0--9)} & \multicolumn{3}{c}{OpenVE-Bench (1--5)} & \multicolumn{3}{c}{FiVE-Acc (\%)} \\
\cmidrule(lr){2-4}\cmidrule(lr){5-7}\cmidrule(l){8-10}
Method & Add & Remove & Overall & Add & Remove & Overall & Add & Remove & Overall \\
\midrule
MiniMax H3 (base) & 7.28 & 6.20 & 6.54 & 2.72 & 2.46 & 2.99 & \textbf{94.4} & 45.0 & 68.0 \\
\ours \methodname (ours) & \textbf{7.65} & \textbf{7.17} & \textbf{7.27} & \textbf{3.07} & \textbf{3.72} & \textbf{3.34} & \textbf{94.4} & \textbf{70.0} & \textbf{76.1} \\
\bottomrule
\end{tabular}
\caption{\textbf{General editing on public benchmarks.} H3 and \methodname share generation and evaluation settings on EditVerseBench~\cite{ju2025editverse}, OpenVE-Bench~\cite{he2025openve}, and FiVE~\cite{li2025five}. Overall covers all categories. On released EditVerseBench videos, the same judge scores VACE~\cite{jiang2025vace} 5.64, Lucy-Edit~\cite{decart2025lucyedit} 5.66, Se\~norita-2M~\cite{zi2025senorita} 6.68, Runway 7.26, and EditVerse~\cite{ju2025editverse} 7.37.}
\label{tab:editverse}
\end{table*}

\begin{table}[t]
\centering
\small
\setlength{\tabcolsep}{3.5pt}
\begin{tabular}{@{}lcccccc@{}}
\toprule
 & \multicolumn{2}{c}{Add} & \multicolumn{2}{c}{Remove} & \multicolumn{2}{c}{Overall} \\
\cmidrule(lr){2-3}\cmidrule(lr){4-5}\cmidrule(l){6-7}
Setting & Succ. & Phys. & Succ. & Phys. & Succ. & Phys. \\
\midrule
Query       & 48.4 & 0.546 & 57.4 & 0.603 & 51.4 & 0.565 \\
Description & 54.8 & 0.597 & 87.2 & 0.842 & 65.7 & 0.679 \\
\midrule
\ours Full \methodname & \textbf{69.9} & \textbf{0.765} & \textbf{91.5} & \textbf{0.897} & \textbf{77.1} & \textbf{0.810} \\
\bottomrule
\end{tabular}
\caption{\textbf{Prompt controls and full \methodname.} The Editor receives a minimal query or a description omitting physical consequences. Full \methodname reports the Reasoner + Editor result from \cref{tab:main}.}
\label{tab:cow_content}
\par\medskip
\includegraphics[width=\columnwidth]{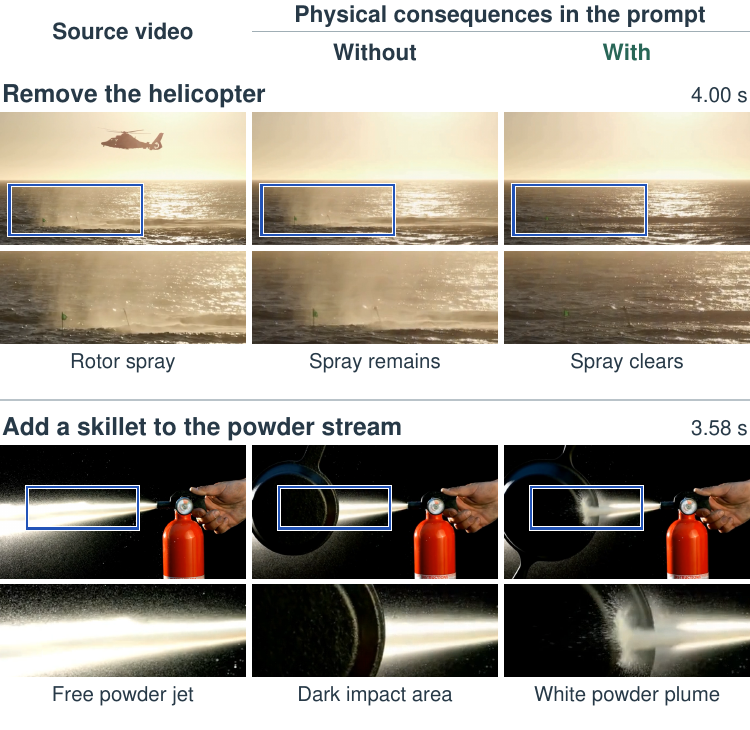}
\captionof{figure}{\textbf{Prompt ablation on physical consequences.} For each source video, the same Editor receives a Description prompt (Without) or a full CoW (With). Crops show rotor spray after helicopter removal (top) and powder hitting the added skillet (bottom).}
\label{fig:prompt_effects_pair}
\end{table}

\paragraph{Implementation details}
Candidate edits of the editing teacher are generated by H3 and checked by Gemini~3.8 Flash and human annotators; the reasoning teacher is Gemini~3.8 Flash.
The training data for both the Reasoner and the Editor are disjoint at the source-video level from \benchname and all public benchmarks used in our evaluation.
We train the Qwen3-VL-8B-Instruct Reasoner on equal numbers of addition and removal examples.
Videos are sampled at 4 frames per second with at most 64 frames; we freeze the vision encoder and fully fine-tune the language model with a learning rate of $10^{-5}$ and cosine decay.
The Editor is MiniMax H3, fine-tuned with LoRA of rank 32 on the edit pairs of \dataname and their CoWs at 480p, with full clips grouped into duration buckets.
The edit-region weight is $\lambda=2$. The mask $M$ averages the channel-mean latent difference over $3\times3$ spatial neighborhoods, marks a cell when it exceeds the per-frame median by four median absolute deviations, and is cleaned with small morphological operations.
At inference, the Editor uses 28 sampling steps with CFG set to 1.

\paragraph{Baselines and evaluation}
We compare with two closed-source editors (HappyHorse 1.0 Video Edit and Kling V3 Omni), 13 open-source editors at their official resolutions, and our base model MiniMax H3.
Unless stated otherwise, every model receives the original short user query of each \benchname case, and we report the edit success rate (Succ.) and the physics score (Phys.) defined in \cref{sec:bench}.

\paragraph{Main results}
\Cref{tab:main} compares all models under the same user query.
\methodname succeeds on 77.1\% of the cases, compared with 41.4\% for its base model H3 and 47.9\% for Bernini~\cite{liu2026bernini}, the strongest open-source editor. The two closed-source editors reach 57.1\% (HappyHorse) and 54.3\% (Kling). \methodname leads on addition (69.9\%) and ties Kling on removal (43 of 47 cases, 91.5\%).
\methodname achieves a mean physics score of 0.810, compared with 0.435 for H3 and 0.639 for Bernini.
Most open-source editors fail on addition almost entirely, with success below 11\% for all but Bernini, because they either never produce the object or produce it without any response from the scene.
\Cref{tab:class} breaks the main comparison down by the seven classes of physical consequences.
\methodname achieves the highest success in every class, ahead of its base model and all evaluated open- and closed-source editors.
Its lead is largest where the consequence changes the material of the scene, such as deformation and cutting (80\% versus 40\% for H3 and 30\% for Bernini) and smoke, fire, and heat (60\% versus 20\% and 25\%), whereas most open-source editors succeed on few cases in any class.

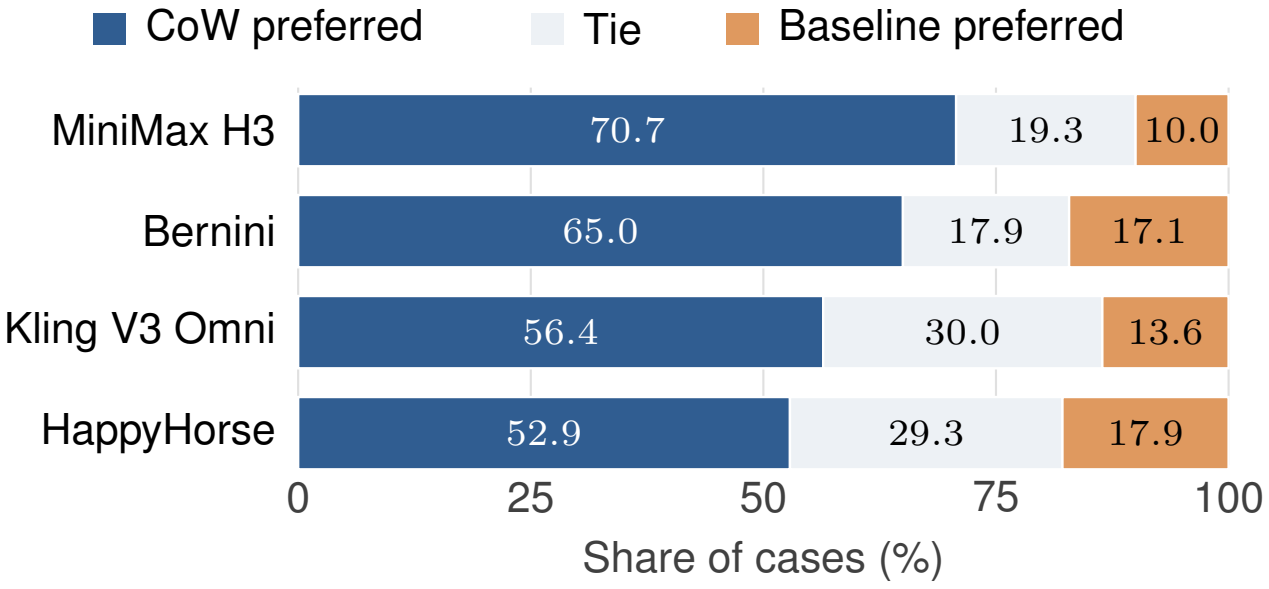
\begin{figure}[t]
\centering
\definecolor{prefcow}{HTML}{305D91}
\definecolor{preftie}{HTML}{EDF1F5}
\definecolor{prefbase}{HTML}{DF995F}
\resizebox{\columnwidth}{!}{%
\begin{tikzpicture}[x=1.75pt,y=1pt,font=\sffamily\fontsize{8}{9}\selectfont,
                    every node/.style={inner sep=0pt}]
  % The bars use case counts so their widths sum to exactly 100 percent.
  \foreach \tick in {0,25,50,75,100}{
    \draw[black!12] (\tick,4) -- (\tick,75);
    \node[below,text=black!75] at (\tick,1) {\tick};
  }
  \foreach \name/\row/\wins/\ties/\losses in {
    MiniMax H3/67/99/27/14,
    Bernini/48/91/25/24,
    Kling V3 Omni/29/79/42/19,
    HappyHorse/10/74/41/25}{
    \node[left=4pt] at (0,\row) {\name};
    \foreach \start/\count/\fillcolor/\ink in {
      0/\wins/prefcow/white,
      \wins/\ties/preftie/black,
      {\wins+\ties}/\losses/prefbase/black}{
      \filldraw[fill=\fillcolor,draw=white,line width=.45pt]
        ({100*(\start)/140},\row-6.8) rectangle ({100*(\start+\count)/140},\row+6.8);
      \pgfmathparse{100*\count/140}
      \edef\share{\pgfmathresult}
      \node[text=\ink,font=\sffamily\bfseries\fontsize{7.1}{8}\selectfont]
        at ({100*(\start+\count/2)/140},\row)
        {\pgfmathprintnumber[fixed,precision=1,fixed zerofill]{\share}};
    }
  }
  \node[anchor=north,text=black!75] at (50,-10) {Share of cases (\%)};
  \foreach \pos/\shade/\entry in {-22/prefcow/{\methodname preferred},
                                  25/preftie/Tie,46/prefbase/{Baseline preferred}}{
    \fill[\shade] (\pos,83) rectangle ++(3.5,6);
    \node[anchor=west] at (\pos+5.5,86) {\entry};
  }
\end{tikzpicture}%
}
\caption{\textbf{Human pairwise preferences on \benchname.}
Each bar shows the percentage of comparisons favoring \methodname, favoring neither editor (tie), or favoring the named baseline.}
\label{fig:simulated_preferences}
\end{figure}

\paragraph{Human preference evaluation}
Human evaluators compared the edits produced by \methodname and each baseline for the same \benchname input, selecting their preferred edit or marking a tie (\cref{fig:simulated_preferences}).
They preferred \methodname in 70.7\% of comparisons with MiniMax H3, 65.0\% with Bernini, 56.4\% with Kling V3 Omni, and 52.9\% with HappyHorse.

\paragraph{Editing with a reference CoW}
To evaluate the Editor separately from the Reasoner, we give each editor the same reference CoW for a given case (\cref{tab:cow_given}). In the main comparison (\cref{tab:main}), our Reasoner predicts the CoW from $(V,q)$ alone.
The CoW helps the strong editors (Bernini rises from 47.9\% to 60.7\% and H3 from 41.4\% to 64.3\%), confirming that making the physical changes explicit is useful in itself, yet Editor still reaches the highest success of 77.9\%, showing that CoW distillation teaches the editor to render the described consequences rather than only to follow longer text.
The Editor leads H3 in all seven classes. It beats Bernini in five, ties on reflection and transmission, and trails by one case on collision and chain reaction.

\paragraph{Ablation of the two students}
\Cref{tab:ablation} varies the reasoner that turns the user query into a CoW and the editor that renders it.
For both editors, the Reasoner is clearly better than feeding the raw query (H3: 41.4\%$\to$65.0\%; Editor: 47.9\%$\to$77.1\%) and better than an untrained vision-language model prompted to write the same kind of description (54.3\% and 60.7\%), so the ability to infer how the world changes comes from distillation rather than from the base VLM.
With the Reasoner fixed, replacing H3 with the trained Editor raises edit success from 65.0\% to 77.1\%.

\paragraph{Editor inputs}
With the Editor fixed, success rises from 51.4\% with a minimal query to 65.7\% with a description that omits the physical consequences (\cref{tab:cow_content}).
For comparison, the full system uses the trained Reasoner to write its own CoW from the source video and original query. It succeeds on 65 of 93 additions and 43 of 47 removals, or 77.1\% overall (\cref{tab:main}).
In a separate prompt ablation (\cref{fig:prompt_effects_pair}), the same Editor completes both object edits under either prompt. With the full CoW, the rotor spray clears after the helicopter is removed, and a white plume forms where the powder jet strikes the added skillet.
An editor fine-tuned with short queries also obtains a higher physics score when the consequences are included (0.721 to 0.794).

\paragraph{General editing ability}
To check that world-consistent editing does not come at the cost of general editing, we evaluate on three public benchmarks that cover stylization, background change, local edits, and object addition and removal (\cref{tab:editverse}).
Under the same generation and evaluation setting, \methodname improves over its base model H3 on all three: from 6.54 to 7.27 on EditVerseBench, from 2.99 to 3.34 on OpenVE-Bench, and from 68.0\% to 76.1\% on FiVE-Acc.
The gain is largest on object removal, from 2.46 to 3.72 on OpenVE-Bench and from 45.0\% to 70.0\% on FiVE, since removing an object also requires removing the shadows, reflections, and other consequences it causes, which is exactly what the CoW reasons about explicitly.
Both models tie on FiVE object addition.
On EditVerseBench, \methodname scores 7.27, comparable to Runway's 7.26.

\subsection{CoW-to-Query Distillation}
\label{sec:query-distillation}

\begin{table}[t]
\centering
\small
\setlength{\tabcolsep}{5pt}
\begin{tabular}{@{}lrr@{}}
\toprule
Short-query model & Succ. (\%) $\uparrow$ & Phys. $\uparrow$ \\
\midrule
Short-query SFT & 55.71 & 0.645 \\
\ours CoW-distilled & \textbf{60.00} & \textbf{0.663} \\
\bottomrule
\end{tabular}
\caption{\textbf{CoW-to-query distillation.} Both models use the original short queries, generation seed 43, 28 sampling steps and CFG 1 on the same 140 cases. The checkpoint was selected in a preliminary screening. Phys. is the mean physics score on $[0,1]$.}
\label{tab:query-distillation}
\end{table}

We compare the query-only editor of \cref{sec:method:query-distill} with its short-query SFT initialization.
We train a rank-32 LoRA with effective batch size 32 and learning rate $3\times10^{-5}$, drawing 70\% of noise levels from $\sigma\in[0.5,0.9]$ and the rest from the original schedule.
Both models use the original short queries, 28 sampling steps, CFG~1, and three scoring runs per output. Evaluation uses fresh generation noise (seed 43) on the same 140 \benchname scenes used for checkpoint screening.
Distillation raises edit success from 78 to 84 cases (55.71\% to 60.00\%) and the mean physics score from 0.645 to 0.663 (\cref{tab:query-distillation}), suggesting that long-CoW supervision can benefit a standalone editor at inference.

\section{Conclusion}
\label{sec:conclusion}

We have presented Chain-of-World (\methodname), an agentic framework for world-consistent video editing.
\methodname makes explicit, as a chain-of-thought, how the world changes according to the user input, and uses it to guide an editing model to render the physical consequences of an edit.
A vision-language teacher writes CoW prompts from source videos and user queries to supervise the Reasoner. H3 then generates candidate edits from the videos and prompts. The verified edits yield \dataname, a dataset of 6.2K video-editing training examples used to fine-tune H3 with LoRA.
To evaluate physical world changes, we further built \benchname, 140 real videos covering seven classes of physical consequences with item-by-item checklists.
On \benchname, \methodname succeeds on 77.1\% of the cases, compared with 41.4\% for its base model and 47.9\% for the best of 13 open-source editors, while also improving general editing on three public benchmarks.
We also distill the full CoW into a standalone Editor that takes only the source video and short query at inference. This raises edit success from 55.7\% to 60.0\% over its short-query initialization.

\section*{LLM Usage Statement}
OpenAI Codex assisted with editing and revising the text, organizing experimental records provided by the authors, checking the literature and citations, adapting the manuscript to the LaTeX template, formatting figures and tables, and checking compilation.
The experimental results reported in this paper are based on the authors' own experiments and records.

{
    \small
    \bibliographystyle{ieeenat_fullname}
    \bibliography{main}
}


\end{document}